%% file: main.tex
\documentclass[11pt,onecolumn,letterpaper]{article}
\usepackage[margin=0.9in]{geometry}
\usepackage{times}
\input{preamble}
\usepackage[numbers,sort&compress]{natbib}
\usepackage[format=plain,labelsep=period,font=small]{caption}
\usepackage[font=footnotesize,skip=3pt,subrefformat=parens]{subcaption}
\usepackage[shortlabels,inline]{enumitem}
\setlist[itemize]{noitemsep,leftmargin=*,topsep=0pt}
\setlist[enumerate]{noitemsep,leftmargin=*,topsep=0pt}

\definecolor{inkblue}{HTML}{192D46}
\definecolor{abstractblue}{HTML}{E5EDF7}
\usepackage[colorlinks,allcolors=inkblue]{hyperref}
\usepackage[capitalize]{cleveref}
\crefname{section}{Sec.}{Secs.}
\crefname{table}{Tab.}{Tabs.}
\title{\bfseries Self-Shot In-Context Learning for Robot-Use Agents}
\author{%
  Qihao Zhao\textsuperscript{1}, Zeyang Guan\textsuperscript{1},
  Yangyu Huang\textsuperscript{2}\thanks{Corresponding authors: Yangyu Huang and Kim-Hui Yap.}, Yalun Dai\textsuperscript{1},
  Lingao Xiao\textsuperscript{3}\\[3pt]
  Rui Gong\textsuperscript{1}, Haozhe Du\textsuperscript{3},
  Xuehui Yu\textsuperscript{3}, Hao Li\textsuperscript{1},
  Yunqi Cao\textsuperscript{4}\\[3pt]
  Luming Zhan\textsuperscript{1}, Ye Lu\textsuperscript{1}, Haowen Bai\textsuperscript{1},
  Scarlett Li\textsuperscript{2}, Kim-Hui Yap\textsuperscript{1*}\\[8pt]
  {\small \textsuperscript{1}Nanyang Technological University\quad
  \textsuperscript{2}Microsoft Research\quad
  \textsuperscript{4}Zhejiang University}\\[2pt]
  {\small \textsuperscript{3}National University of Singapore}\\[7pt]
  {\small\bfseries
    \ifx\projectpageurl\empty
      \textcolor{inkblue}{Project page (coming soon)}%
    \else
      \href{\projectpageurl}{Project page}%
    \fi}%
}
\date{}

\newcommand{\projectpageurl}{https://ai-nuts.github.io/self-shot/}

\newsavebox{\abstractbox}
\renewenvironment{abstract}{%
  \par\noindent
  \setlength{\fboxsep}{12pt}%
  \begin{lrbox}{\abstractbox}%
  \begin{minipage}{\dimexpr\linewidth-2\fboxsep\relax}%
  \color{inkblue}\small
  \noindent\ignorespaces
}{%
  \end{minipage}%
  \end{lrbox}%
  \colorbox{abstractblue}{\usebox{\abstractbox}}\par
}

\input{xref/supp_labels} 
\usepackage{eso-pic}
\newcommand{\afflogos}{%
  \raisebox{\dimexpr0.20in-0.5\height\relax}{\includegraphics[height=0.40in]{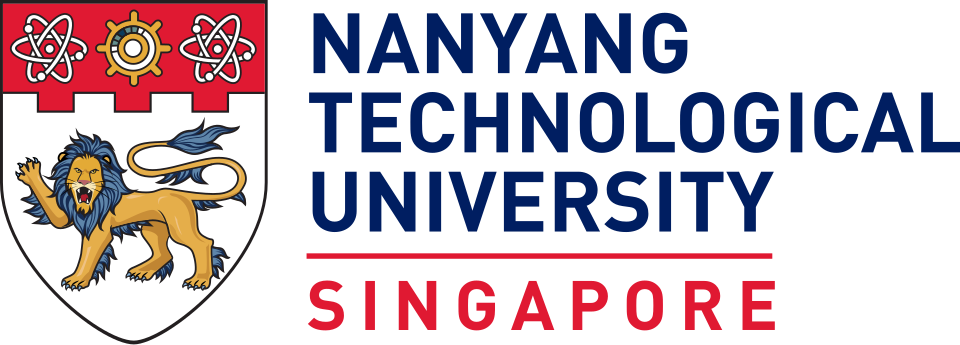}}\hspace{14pt}%
  \raisebox{\dimexpr0.20in-0.5\height\relax}{\includegraphics[height=0.25in]{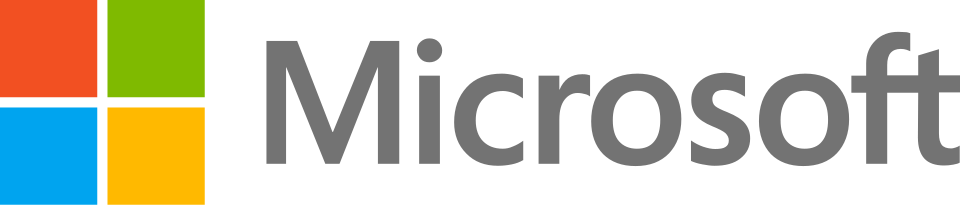}}\hspace{14pt}%
  \raisebox{\dimexpr0.20in-0.5\height\relax}{\includegraphics[height=0.42in]{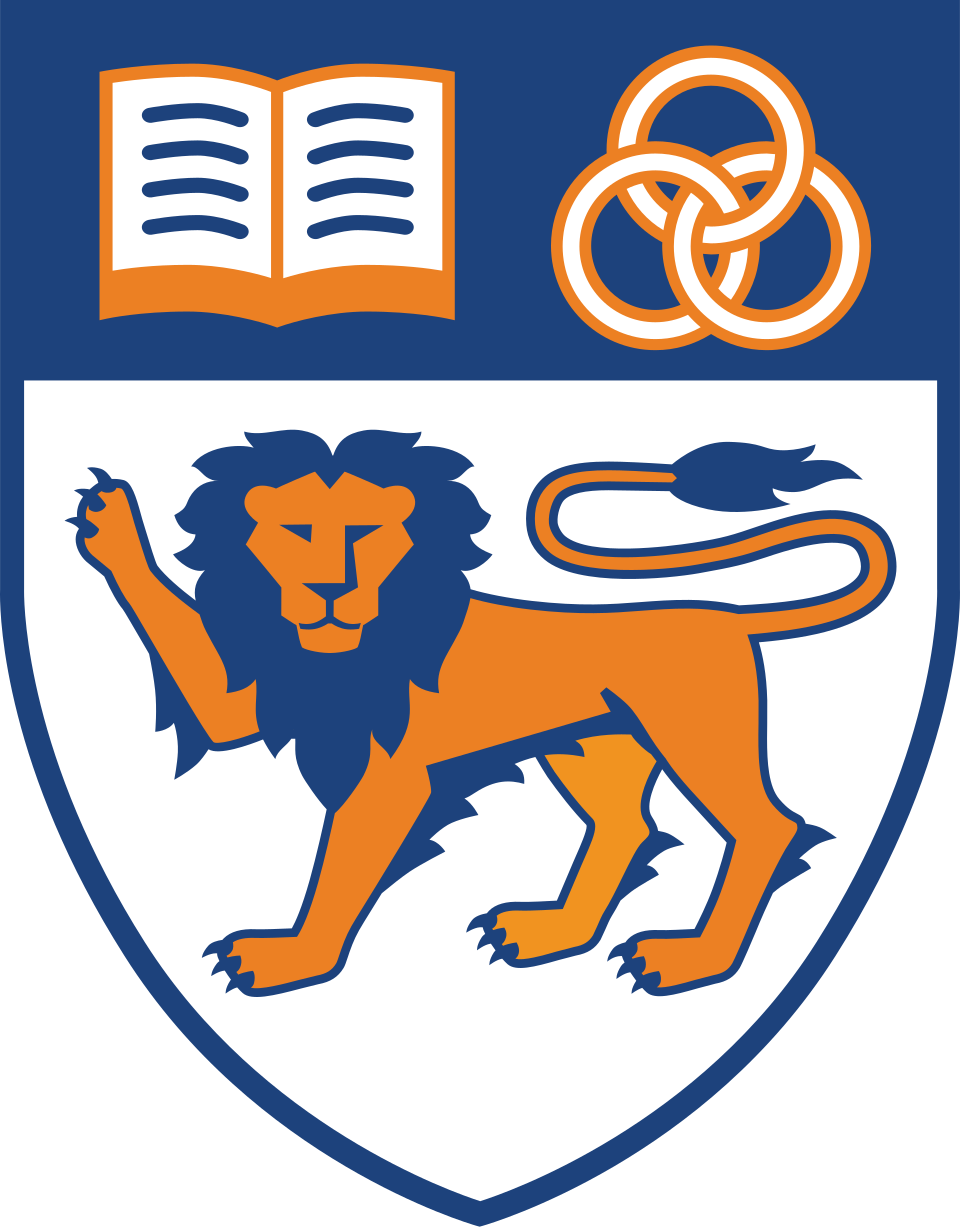}}\hspace{14pt}%
  \raisebox{\dimexpr0.20in-0.5\height\relax}{\includegraphics[height=0.46in]{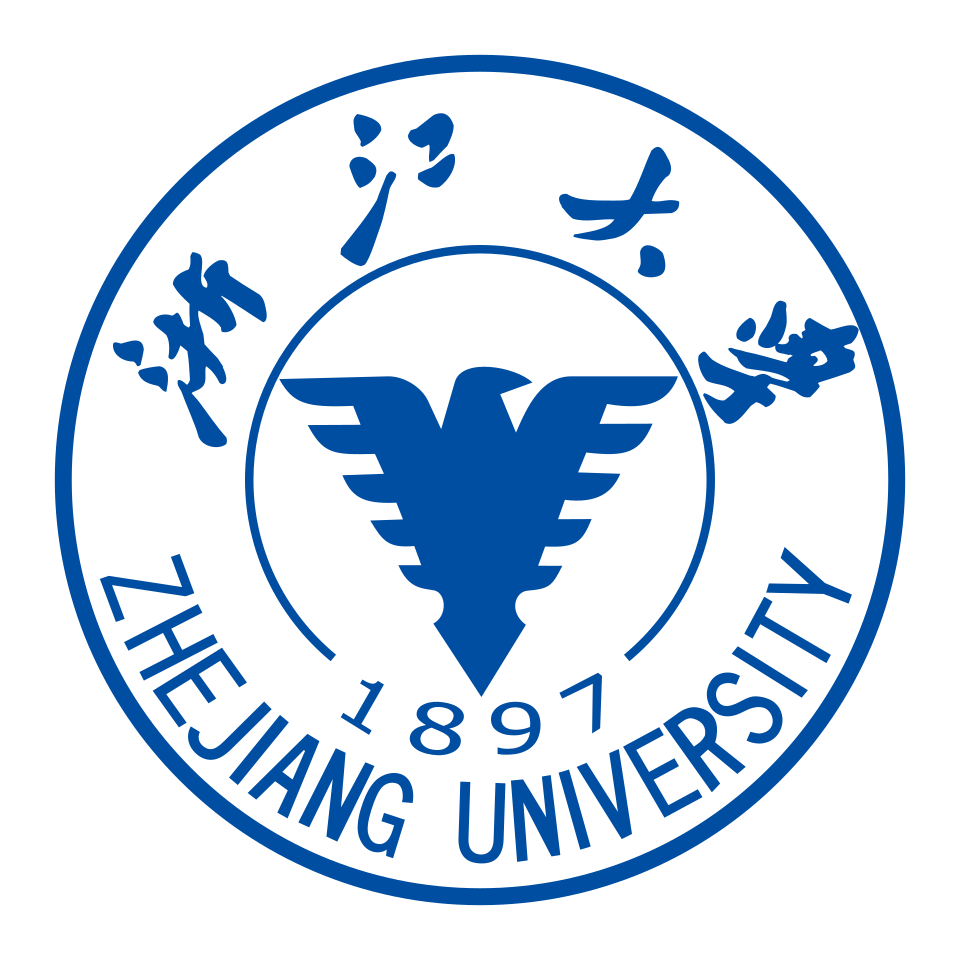}}\hspace{14pt}}

\begin{document}
\AddToShipoutPictureBG*{\AtPageUpperLeft{\hspace*{0.9in}\raisebox{-0.82in}{\afflogos}}}
\maketitle

\input{sec/0_abstract}

\begin{figure}[!t]
  \centering
  \includegraphics[width=\textwidth]{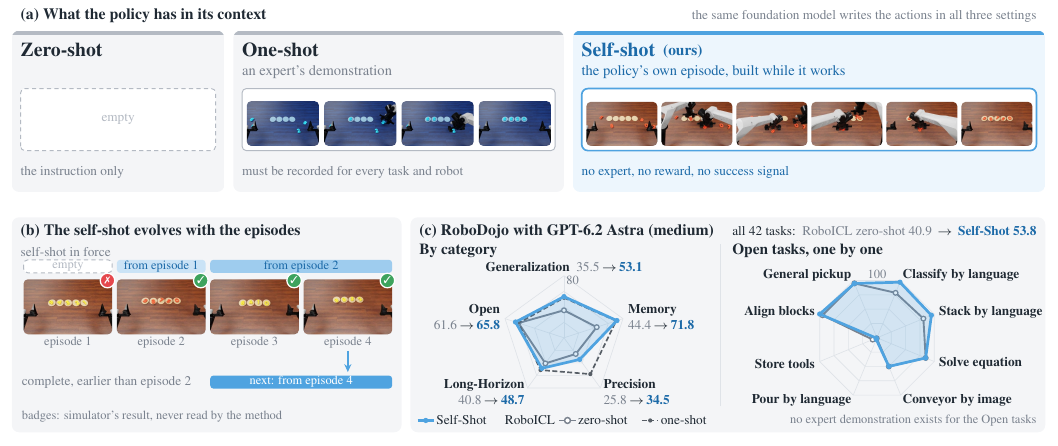}
    \caption{\textbf{Zero-shot, one-shot, self-shot.}
  (a) The same model acts in all three settings, with an empty context, an expert demonstration, or a self-shot.
  (b) Self-Shot reviews each episode from its own observations. The frames show the first four episodes of a pilot run on \emph{Arrange Largest Number}.
  (c) Results with GPT-6.2 Astra (medium) on all 42 RoboDojo tasks (\cref{tab:astra62}). \emph{Left:} mean progress score per category for zero-shot RoboICL, one-shot RoboICL and Self-Shot. The numbers give the zero-shot and Self-Shot means, and the axis ends at 80. The Open tasks have no expert demonstration, so the one-shot curve reuses the zero-shot score on that axis. \emph{Right:} the eight Open tasks one by one, on an axis that ends at 100.}
  \label{fig:teaser}
  \floattight
\end{figure}

\input{sec/1_intro}
\input{sec/2_related}
\input{sec/3_method}
\input{sec/4_experiments}
\input{sec/5_conclusion}
\input{sec/5b_llm_statement}
{
    \small
    \bibliographystyle{ieeenat_fullname}
    \bibliography{main}
}
\end{document}

%% file: preamble.tex
\usepackage{booktabs}
\usepackage{multirow}
\usepackage{amsmath,amssymb}
\usepackage{graphicx}
\usepackage[table]{xcolor}
\usepackage{pifont}
\usepackage{microtype}
\usepackage{algorithm}
\usepackage{algpseudocode}
\definecolor{ssgreen}{HTML}{2E7D1E}
\definecolor{ssred}{HTML}{C94F4A}
\definecolor{ssgray}{HTML}{9AA1A8}
\definecolor{ssrow}{HTML}{EDF6FD}
\newcommand{\method}{Self-Shot}

\newcommand{\ours}{\rowcolor{ssrow}}

\AtBeginDocument{\setlength{\abovedisplayskip}{5pt plus 2pt minus 2pt}\setlength{\belowdisplayskip}{5pt plus 2pt minus 2pt}\setlength{\abovedisplayshortskip}{3pt plus 2pt}\setlength{\belowdisplayshortskip}{4pt plus 2pt minus 2pt}}

\newcommand{\floattight}{\vspace{-0pt}}
\AtBeginDocument{\setlength{\floatsep}{12pt plus 2pt minus 2pt}}

\newcommand{\app}[1]{Appendix~\ref*{#1}}

%% file: sec/0_abstract.tex
\begin{abstract}
General-purpose foundation models can act as robot-use agents that control robots through in-context demonstrations without task-specific training.
However, expert demonstrations must be collected for each task and robot, limiting their use when such data are unavailable.
To address this limitation, we propose \emph{self-shot in-context learning}, in which a robot-use agent builds its own demonstration from experience during deployment.
To realize this setting, we introduce \method{}, which starts without a demonstration and alternates between execution and review.
After each episode, it segments the trajectory into gripper interactions and uses before-and-after images to identify completed steps.
It then composes these interactions with their executed actions into a demonstration, which it updates or retires based on subsequent experience.
In this way, even failed episodes can provide useful examples for later attempts, without expert data, reward, environment-provided success signals, simulator state, or weight updates.
We evaluate \method{} in a streaming setting where every episode, including those before a demonstration is available, contributes to the reported score.
With GPT-6.2 Astra (medium), on all 42 RoboDojo tasks, \method{} raises the mean progress score of zero-shot RoboICL from 40.9 to 53.8 and improves every task category, with the largest gain on Memory tasks (44.4 to 71.8).
On the 34 tasks that have expert demonstrations, it reaches 51.0 without expert data, between zero-shot RoboICL (36.0) and one-shot RoboICL (56.4).
With GPT-6 Astra (xhigh), it raises zero-shot RoboICL from 73.0 to 85.4 on six tasks without expert demonstrations and approaches one-shot RoboICL on 17 tasks with demonstrations (62.8 versus 63.6).
With the same model, it also raises success rates from 41.5\% to 52.0\% on ten RoboTwin~2.0 tasks and from 26.7\% to 38.3\% on three real-robot tasks.
\end{abstract}

%% file: sec/1_intro.tex
\section{Introduction}
\label{sec:intro}

General-purpose foundation models, such as GPT-6 Astra~\cite{zhang2026astra}, can act as \emph{robot-use agents}: as computer-use agents operate a computer, they operate a robot directly, reading camera images and robot states and writing low-level actions as text~\cite{liu2026roboicl,su2026gptaspolicy,cheng2026gptpolicy,guo2026robodawn}.
We refer to such an agent as a robot policy.
These policies may use demonstrations in their context to guide their behavior without any task-specific weight updates.
However, obtaining suitable expert demonstrations across tasks and robot platforms requires additional data collection.
When no demonstration is available, the policy must act zero-shot.
For instance, RoboICL~\cite{liu2026roboicl} leverages expert demonstrations where available on RoboDojo~\cite{chen2026robodojo}, but runs zero-shot on its open tasks.
This reliance limits demonstration-based in-context control to tasks lacking expert data.

To alleviate this dependence, we propose \emph{self-shot in-context learning}, where a robot policy constructs its own demonstration from experience during deployment (\cref{fig:teaser}).
Whereas zero-shot control uses no demonstration and one-shot control uses an expert's demonstration, self-shot uses a demonstration assembled from the policy's own interactions. Moreover, useful examples don't have to come from a fully successful episode; even a failed episode may contain interactions that complete individual task steps.
The policy can store these interactions to help guide future attempts while leaving its weights unchanged.
We consider this setting as a stream of episodes on successive task layouts. All the episodes contribute to the reported result, even those before a demonstration becomes available.

However, turning these episodes into a useful demonstration presents three challenges.
First, an episode may contain both effective actions and mistakes, so the policy must decide which interactions are worth retaining.
Second, it does not get rewards or success labels provided by the environment in our setting, and has to evaluate the progress based on its own observations.
Third, a demonstration that seems useful in one instance may mislead in later attempts and must be revised as new evidence of execution becomes available.
These challenges together require a mechanism to select useful experience, evaluate it without external evaluation feedback, and retain it across episodes.

To address these challenges, we introduce \method{}, which alternates between execution and review.
The policy starts without a demonstration, and after each episode the \emph{Self-Shot Builder} reviews the recorded experience in four steps.
First, \emph{Slice} divides the episode into gripper interactions.
Then, \emph{Judge} uses the model to determine which interactions completed task steps and whether the final scene meets the task requirements.
Based on these judgments, \emph{Compose} constructs a candidate demonstration from recorded observations and actions taken, preserving useful interactions even if the source episodes failed.
Finally, \emph{Revise} updates the demonstration when a better candidate is available and retire one associated with repeated poor outcomes.
The next episode reads the resulting self-shot which allows the policy to reuse and revise its experience as execution continues.

Several recent systems reuse a policy's own rollouts without updating its weights~\cite{fang2026wicl,du2026sera,wang2026shaper,kumar2026aor,huang2026rax,hu2026etm,tian2026physevo,zeng2026lexp,guan2026seek}.
The difference is in both the experience that is retained and the feedback that is used to build it.
They retain experience in the form of text memories, skills, and code. Inputs supported vary and can include demonstrations by experts, predefined skills, trained low-level policies, or verdicts from the simulator.
\method{} instead builds an in-context demonstration in the policy’s own action space from its recorded images, robot states and issued actions.
It does not require expert demonstrations or evaluation environment feedback and does not add a task-specific trained policy or skill layer on top of the underlying controller.

We evaluate \method{} on RoboDojo, on ten tasks of RoboTwin~2.0~\cite{chen2025robotwin2}, and on three real-robot tasks.
With GPT-6.2 Astra at medium reasoning effort, we run all 42 RoboDojo tasks.
\method{} raises the mean progress score of zero-shot RoboICL from 40.9 to 53.8, scores above it on 31 tasks and below it on 4, and gains most on Memory tasks (44.4 to 71.8).
On the 34 tasks with expert demonstrations, it reaches 51.0 without expert data, against 36.0 for zero-shot and 56.4 for one-shot RoboICL, and it remains behind mainly on tasks requiring precise action sequences.
With GPT-6 Astra at xhigh reasoning effort, we use RoboICL's published results on 23 RoboDojo tasks as baselines.
On the six Open tasks, \method{} raises the mean progress score of zero-shot RoboICL from 73.0 to 85.4, including an increase from 22.0 to 66.0 on \emph{Pick from Conveyor by Image}, and on the 17 tasks with expert demonstrations it achieves a similar mean score to one-shot RoboICL (62.8 versus 63.6).
With the same model, it raises the mean success rate from 41.5\% to 52.0\% on the ten RoboTwin~2.0 tasks and from 26.7\% to 38.3\% on the three real-robot tasks.

Our contributions are threefold.
\begin{itemize}
  \item We propose \textbf{self-shot in-context learning} for robot-use agents, in which a robot policy builds its own demonstration during deployment without expert demonstrations, environment-provided evaluation feedback or weight updates, and every episode contributes to evaluation.
  \item We introduce the \textbf{Self-Shot Builder}, which selects, composes and revises demonstrations from the policy's own execution experience, including useful interactions from failed episodes.
  \item We evaluate \method{} on \textbf{two simulation benchmarks and a real robot}, and analyze the roles of its components and the agreement between the model's judgments and simulator outcomes.
\end{itemize}

%% file: sec/2_related.tex
\section{Related Work}
\label{sec:related}

\paragraph{In-context learning in trained robot policies.}
A line of work trains or post-trains robot policies to condition on demonstrations at test time~\cite{fu2024icrt,vosylius2025instant,sridhar2025ricl,ding2026contextflow,li2026simpleicl,jiang2026robottt}.
Recently, vision-language-action models (VLAs) have been using retrieved fragments, value estimates or learned embeddings to guide their actions~\cite{yang2026icivla,macesanu2026victr,liu2026robotaembed}.
Some reuse their own rollouts as memories of successes, guidance from traces of success and failure, or encoded context~\cite{zhao2026retrievesteer,zhang2026traceflow,chen2026zeva,zhang2026selfadaptive}; others keep the history of the current episode~\cite{pala2026membodied}.
These methods change the conditioning or the action generation of learned robot policies~\cite{huang2026iclsurvey}.
\method{} instead utilizes the in-context ability of a general-purpose foundation model, without any task-specific training or weight update.
Its demonstration is composed of recorded images and action rows directly fed in the model context.

\paragraph{Foundation models as robot-use agents.}
Early approaches used language models to plan over pre-defined skills or code to invoke them \cite{ahn2022saycan,liang2023cap,huang2023voxposer}.
Later work showed that models can continue numeric action sequences from in-context examples~\cite{mirchandani2023pattern,dipalo2024kat,yin2024roboprompt,palma2026bicicle,sato2026sail}, and recent robot-use agents generate low-level robot actions directly from visual observations~\cite{zhang2026astra,su2026gptaspolicy,guo2026robodawn,cheng2026gptpolicy,chen2026showharness,liu2026roboicl,bao2026rvicl,wang2026tactileeta,yang2026astratactile}.
In this line, RoboICL~\cite{liu2026roboicl} fuses expert demos with memory of the current episode.
Other methods leverage different interfaces for control: RoboDawn~\cite{guo2026robodawn} provides expert demonstrations of discrete commands; PyRUA-Lean~\cite{si2026pyrua} generates programs over perception and motion primitives; and PhysEvo~\cite{tian2026physevo} uses a second agent to revise tools and skills.
\method{} builds upon the controller of RoboICL and substitutes the expert demonstration with experience from the episodes of the policy itself.
Since PyRUA-Lean and PhysEvo have different interfaces, \cref{sec:exp} segregates their results from comparisons within our harness.
Beyond the context of the current episode, another line of work retains experience across episodes to guide subsequent attempts. 

\begin{table}[t]
\centering
\small
\setlength{\tabcolsep}{4pt}
\renewcommand{\arraystretch}{1.09}
\caption{\textbf{What each method carries across episodes.} ``Expert'' says whether the listed configuration uses an expert demonstration. ``Interface'' describes how actions are specified or requested (VLA denotes a trained policy). $^\dagger$Or the benchmark's own action interface.}
\label{tab:compare}
\begin{tabular*}{0.94\linewidth}{@{\extracolsep{\fill}}lccl@{}}
\toprule
Method & Expert & Low level & Carried across episodes \\
\midrule
RoboICL 0-shot~\cite{liu2026roboicl} & no & action rows & nothing \\
RoboICL 1-shot~\cite{liu2026roboicl} & yes & action rows & the expert demo \\
PyRUA-Lean~\cite{si2026pyrua} & no & primitives & nothing \\
PhysEvo~\cite{tian2026physevo} & no & tools, skills & tools and skills \\
RoboScript~\cite{fang2026wicl} & yes & skills & text memory \\
SERA~\cite{du2026sera} & no & VLA & harness revisions \\
SHAPER~\cite{wang2026shaper} & no & VLA$^\dagger$ & skills, context code \\
AOR~\cite{kumar2026aor}, COAP~\cite{hu2026etm} & no & code & control code \\
\ours \method{} (ours) & no & action rows & own demo \\
\bottomrule
\end{tabular*}
\floattight
\end{table}
\paragraph{Improving a policy from its own rollouts.}
RoboScript~\cite{fang2026wicl} operates through a skill interface, beginning with an expert demonstration and retaining rehearsal feedback in text memory.
SERA~\cite{du2026sera}, SHAPER~\cite{wang2026shaper} and related harnesses~\cite{ding2026zetta,ju2026embodiskill,zhang2026harnessvla,yu2026robodoctor} revise guidance or skills around a trained controller.
Other methods evolve lessons, knowledge or tools around a fixed model~\cite{zeng2026lexp,bao2026roboharnevo,guan2026seek}.
Act-Observe-Rewrite~\cite{kumar2026aor}, RAX~\cite{huang2026rax}, Skill-RSI~\cite{bai2026skillrsi} and Code-Only-as-Policy (COAP)~\cite{hu2026etm} revise control code; related approaches replan in code~\cite{naouali2026vlcp} or learn a value function~\cite{giridhar2026qplanning}.
Experience can also be reused as a recorded successful execution~\cite{he2026astraexp} or as demonstrations for training a local policy~\cite{kim2026bridging}.
The differences among these works lie in what they retain and how that experience affects subsequent actions (\cref{tab:compare}).
\method{} assembles an in-context demonstration from recorded images and action rows, including useful interactions from failed episodes, and revises it during deployment.
It does not require an expert demonstration, or environment-provided rewards or success labels. It does not add any trained policy or predefined skill layer to RoboICL's controller.

\paragraph{Self-generated examples and visual feedback.}
Language agents reuse their own trajectories as in-context examples~\cite{sarukkai2025selfgen} or retain verbal lessons from previous attempts~\cite{shinn2023reflexion,zhao2024expel,sarch2024ical}.
However, for robot manipulation the selection of useful experience also requires an evaluation of the execution of the actions in terms of accomplishment.
Related work utilizes vision-language models to judge success, estimate progress, or explain failures from images~\cite{du2023success,ma2025gvl,liu2023reflect}.
\method{} uses such visual judgments to select recorded interactions and build a demonstration for future episodes.
The judgment is based on the model’s observations, not on rewards or success labels from the environment.
The term self-shot also appears in few-shot video segmentation, where it refers to the retrieval of unlabeled support videos~\cite{yang2022selfshot}; here it refers to a demonstration assembled from the robot policy's own execution experience.

%% file: sec/3_method.tex
\section{Method}
\label{sec:method}

\method{} alternates between acting on a task and reviewing the resulting experience to build a demonstration for subsequent episodes.
We first define this setting and then describe the four steps of the Self-Shot Builder: Slice, Judge, Compose and Revise.

\begin{figure*}[t]
\centering
\includegraphics[width=\textwidth]{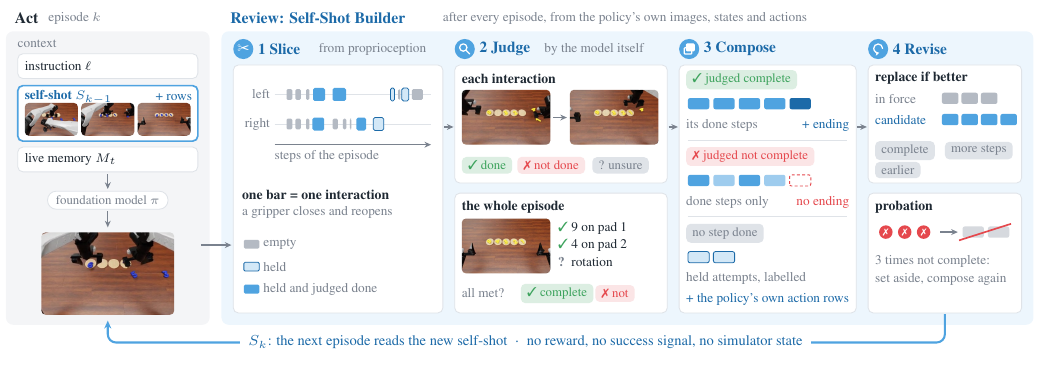}
\caption{\textbf{\method{}.} The policy \emph{acts} on the next episode with the self-shot in force, and the Self-Shot Builder \emph{reviews} the finished episode in four steps. Slice breaks it down into gripper-interactions from proprioception Judge lets the model decide which interactions completed a step and whether the policy finished the task. Compose assembles the completed interactions, with the action rows that the policy issued, into a candidate. If an episode is marked complete, it contributes its selected interactions and ending; if it is not complete, Compose uses partial interactions and omits the ending. Revise decides whether the candidate replaces the self-shot in force. The review does not introduce any rewards from the environment or success labels.}
\label{fig:method}
\floattight
\vspace{-10px}
\end{figure*}

\subsection{Setting and overview}
\label{sec:overview}

\paragraph{Policy.}
We build on the in-context policy of RoboICL~\cite{liu2026roboicl}, where a general-purpose foundation model $\pi$ controls two arms.
At each call, the model reads a context and writes $h$ rows of end-effector increments that the robot executes,
\begin{equation}
a_{t+1:t+h}=\pi(C_t),\qquad C_t=(\ell,\,d,\,M_t),
\label{eq:policy}
\end{equation}
where $\ell$ is the task instruction, $d$ an optional demonstration and $M_t$ the memory of observations and actions from the current episode.
The weights of $\pi$ stay fixed.

\paragraph{Self-shot setting.}
A task is a stream of layouts $L_1,\dots,L_N$ and the policy acts on each layout once, in order.
The policy is not shown by the experts and all the episodes contribute to the result.
The task instruction and the public task documentation define the goal.
The builder uses only logged images, robot states, and issued actions to evaluate execution results across episodes.
It receives no rewards, success labels or simulator state from the environment, nor does it use the environment's episode-termination step as evidence of success.
Observation and action interfaces are identical to zero-shot RoboICL. The self-shot adds selected experience from previous episodes.

\paragraph{Overview.}
\method{} fills the demonstration slot with a \emph{self-shot} $S$, a demonstration composed from recorded interactions and the model’s judgments of their outcomes (\cref{fig:method}).
Episode $k$ acts with $C_t=(\ell,\,S_{k-1},\,M_t)$, where $S_0=\emptyset$, so the first episode is zero-shot.
The Self-Shot Builder reviews the recording after each episode and returns $S_k$ for the next episode.
It first segments the episode into interactions and judges their outcomes.
Then it composes a candidate and decides whether to update the current self-shot.

\subsection{Slice}
\label{sec:slice}

First, the builder chunks the episode into gripper interactions, to recover useful parts.
We define an interaction as the time between a gripper closing and the next opening.
The builder finds these interactions from proprioception alone. So this step doesn't need a model call.
It signals an interaction \emph{held} if the finger opening and hand motion suggest that an object was lifted.
Formally, it requires: $\bar g\ge\tau_g$ and $\max_t z_t-z_s\ge\tau_z$ where $\bar g$ is the median finger opening while closed, $z_t$ the hand height and $s$ the closing step. The maximum is taken over the closed interval.
If there is no closure satisfying the finger-opening condition, then the builder passes closures and then a rise of the hand to Judge instead, to test thin objects like cloth (\app{app:impl}).
Slice finds candidate interactions and the next step determines whether or not they completed task steps.

\subsection{Judge}
\label{sec:judge}

So interaction boundaries do not determine task progress.
Thus, the builder asks the same model $\pi$ to evaluate outcomes at two levels, without any environment signal.

\paragraph{Interactions.}
The model observes the scene before the gripper closed and after it reopened and the hand withdrew, and responds \emph{done}, \emph{not done} or \emph{unsure} for each candidate interaction from Slice.
This check is local, as it only asks if this interaction completed a step of the task.
Only \emph{done} is a completed step.
Let $D_e$ be the sequence of judged done interactions in episode $e$, sorted by occurrence.

\paragraph{Episodes.}
After this, the model enumerates the requirements of the task from the instruction and the public task documentation, and verifies each one against the final scene.
We define $q_{e,j}=1$ if the model judges that requirement $j$ is satisfied in episode $e$, and $q_{e,j}=0$ otherwise.
An episode is assessed \emph{complete} iff all requirements are assessed met, \begin{equation} c_e=\textstyle\prod_j q_{e,j}. \label{eq:complete} \end{equation} An unclear requirement is treated as unmet, which is conservative decision rule.
These are model judgments, not ground-truth labels; their agreement with simulator outcomes is evaluated in \cref{sec:analysis}.

\subsection{Compose}
\label{sec:compose}

Given these judgments, Compose prefers total executions, but retains partial progress if no total episode can be found.
From the retained episodes, it constructs a candidate self-shot without sources retired by Revise.
Let $ \mathcal{E}^{+}=\{e: c_e=1\}$ be the set of episodes deemed complete and $t_e$ be the step at which the last completed interaction of $e$ terminated.
The rule has three cases with $J = \max_e |D_e|$.
\begin{equation}
\tilde S=\begin{cases}
D_{e^\star}\ \text{and its ending}, & \mathcal{E}^{+}\neq\emptyset,\\
(u^\star_1,\dots,u^\star_J), & \mathcal{E}^{+}=\emptyset,\ \bigcup_e D_e\neq\emptyset,\\
\text{held interactions}, & \text{otherwise}.
\end{cases}
\label{eq:compose}
\end{equation}
where $e^\star=\arg\min_{e\in\mathcal{E}^{+}}t_e$ chooses the entire episode with the earliest ending interaction.
If no one is complete, $u^\star_j$ selects the $j$-th element of $D_e$ which requires the least number of control steps from the last gripper reopening until the result of the interaction.
The index $j$ indicates order of occurence, not an identity of task step.
Each selected interaction is therefore referenced to the episode where it occurred. The self-shot thus contains examples, not a single continuous trajectory.
If all $D_e$ are empty, Compose selects the episode with the maximum number of held interactions and labels them as unfinished attempts.
Tie-breaking and formatting details are given in \app{app:impl}.
The ending is all the way from the last completed interaction to the end of the episode.
We limit it to four action chunks and show it only in the first case.
Thus, incomplete episodes contribute interaction examples but no episode ending.
The header marks the demonstration as incomplete and lists unmet requirements. In every case, the self-shot contains the exact action rows that the policy issued during each shown interaction, from the moment the gripper last reopened to the result.
Images are evenly sampled from the selected parts.

\subsection{Revise}
\label{sec:revise}

A mistaken judgment can introduce a misleading demonstration into later episodes.
Therefore Revise controls candidate replacement and retirement of the current self-shot.
For regular updates, $\tilde S$ replaces $S$ if it is better-ranked, strictly.
The ranking prefers a complete source to an incomplete source.
It prefers an earlier $t_e$ for completed sources and more completed interactions for incomplete sources.
However, a higher initial ranking does not guarantee that the self-shot will help on later layouts.
Therefore revise also traces its later use.
An episode is a \emph{miss} when it is judged incomplete and has fewer interactions judged done than the self-shot shows.
After $R=3$ consecutive misses, the builder excludes the source episodes of $S$ for the rest of the stream and recomputes $\tilde S$ from the remaining episodes.
If none remain, the self-shot is empty until a later episode supplies a candidate.
With $\tilde S$ denoting this recomputed candidate when retirement is triggered, the update is
\begin{equation}
S_k=\begin{cases}
\tilde S, & \tilde S\succ S_{k-1}\ \text{or}\ \text{misses}(S_{k-1})\ge R,\\
S_{k-1}, & \text{otherwise}.
\end{cases}
\label{eq:revise}
\end{equation}
This monitoring reuses Judge's outputs and requires no additional model call.
It allows the builder to discard a demonstration associated with repeated poor outcomes, although retirement still depends on the model's judgments.

\subsection{Using the method}
\label{sec:use}

\paragraph{While working.}
By default, \method{} runs on the stream of \cref{sec:overview}.
The builder reviews every episode and updates the self-shot when the revision criteria are met.
Each review uses two model calls: one batches the candidate interactions, and the other assesses the final scene.

\paragraph{Frozen.}
Alternatively, review can stop after $N$ episodes.
The resulting self-shot can then be held fixed and used on further layouts without between-episode updates (\cref{sec:analysis}).

\paragraph{Implementation.}
We keep RoboICL's tool definition, controller and safety checks unchanged.
The self-shot takes the place of the expert demonstration, so the live memory keeps 12 chunks as in RoboICL's one-shot setting, within the same limit of 50 images.
\app{app:impl} lists all settings.

%% file: sec/4_experiments.tex
\section{Experiments}
\label{sec:exp}

\subsection{Setup}
\label{sec:protocol}

\paragraph{Benchmarks.}
We evaluate on two simulation benchmarks for bimanual manipulation.
On RoboDojo~\cite{chen2026robodojo} we run two evaluations.
The first covers all 42 tasks of its five categories (Generalization, Memory, Precision, Long-Horizon and Open) with GPT-6.2 Astra, and there we run both RoboICL~\cite{liu2026roboicl} and \method{} ourselves.
The second uses GPT-6 Astra and follows the protocol of RoboICL, so that its published numbers are our baselines.
RoboICL's main comparison covers the 30 tasks of four categories (Open, Memory, Precision and Long-Horizon) on the public layouts of seed~0.
It uses 50 layouts for tasks whose layouts vary strongly and 20 for the others.
However, RoboICL waives seven of these tasks and assigns them zero (\app{app:protocol}).
We leave these seven out, which removes zeros from its means, and we average over the 23 remaining tasks.
RoboICL also compares zero-shot and one-shot control task by task, on ten tasks with five layouts each.
One of them, \emph{Make a Kong in Mahjong}, is among the waived ones and scores zero in every column, so we use the other nine.
Three of the nine, \emph{Arrange Largest Number}, \emph{Pack Objects into a Box} and \emph{Fold Clothes}, are not among the 23 tasks above.
The second benchmark is RoboTwin~2.0~\cite{chen2025robotwin2}, where we use the first ten tasks in the domain-randomized setting.

\paragraph{Streaming protocol.}
For each task, \method{} meets the same layouts as RoboICL, in the order of the layout index.
It starts with an empty context and reviews each episode before the next one starts, and we report the mean over all episodes.
Its first episodes therefore run without a self-shot and still count, so the protocol gives \method{} no extra episode and no extra signal.
On the nine tasks, five layouts are too few for a stream.
There \method{} runs a stream of ten layouts, the five of RoboICL and the next five, and we report the mean over all ten.
On RoboTwin~2.0, the stream has 20 randomized scenes per task.

\paragraph{Policy and compared methods.}
Both models run inside RoboICL's public harness.
Our headline experiments use GPT-6.2 Astra at medium reasoning effort on all 42 RoboDojo tasks.
The comparison with RoboICL's published numbers, the ablations, RoboTwin~2.0 and the real robot use GPT-6 Astra at xhigh reasoning effort.
Our main baseline is RoboICL, which runs zero-shot on the Open tasks, where no demonstration exists, and one-shot on all others.
With GPT-6.2 Astra we also run it zero-shot on every task, so that each task with a demonstration has both references.
For reference we also quote RoboProbe~\cite{zhang2026astra}, the official zero-shot agent on the same model.

\paragraph{Metrics and rules.}
On RoboDojo we report the mean progress score per task, and for the differences a 95\% bootstrap interval over tasks.
On RoboTwin~2.0 and on the real robot we report the success rate.
We use the simulator's results for scoring only, and they never reach the method.

\subsection{Main results}
\label{sec:main}

\begin{table}[!t]
\centering
\footnotesize
\setlength{\tabcolsep}{2.5pt}
\renewcommand{\arraystretch}{1.02}
\caption{\textbf{All 42 RoboDojo tasks with GPT-6.2 Astra (medium reasoning effort).}
Mean progress score (0--100) per task. RoboICL runs zero-shot (Zero) and, where an expert demonstration exists, one-shot (One). \method{} starts every stream with an empty context. Bold rows give the mean of a category, with its number of tasks in parentheses, and each mean weights its tasks equally.}
\label{tab:astra62}
\begin{minipage}[t]{0.488\linewidth}
\begin{tabular*}{\linewidth}[t]{@{\extracolsep{\fill}}lrr>{\columncolor{ssrow}}r@{}}
\toprule
& \multicolumn{2}{c}{RoboICL} & \\
\cmidrule(lr){2-3}
Task & Zero & One & \method{} \\
\midrule
\textbf{Memory} (6) & \textbf{44.42} & \textbf{70.83} & \textbf{71.79} \\
\quad Cover Blocks & 67.00 & 100.00 & 95.75 \\
\quad Imitate Sorting Sequence & 89.50 & 100.00 & 100.00 \\
\quad Match and Pick from Conveyor & 75.00 & 95.00 & 100.00 \\
\quad Press by Number & 20.00 & 75.00 & 50.00 \\
\quad Swap Blocks & 0.00 & 0.00 & 0.00 \\
\quad Swap T & 15.00 & 55.00 & 85.00 \\
\midrule
\textbf{Precision} (8) & \textbf{25.81} & \textbf{57.88} & \textbf{34.50} \\
\quad Build Tower & 8.50 & 73.00 & 10.50 \\
\quad Deposit Coin & 32.00 & 86.00 & 47.00 \\
\quad Fasten Screws & 47.00 & 64.00 & 56.50 \\
\quad Insert Key & 15.00 & 15.00 & 15.00 \\
\quad Insert Tubes & 14.00 & 90.00 & 52.00 \\
\quad Play Xylophone & 35.00 & 50.00 & 5.00 \\
\quad Plug in Charger & 5.00 & 65.00 & 30.00 \\
\quad Pour Balls into Vase & 50.00 & 20.00 & 60.00 \\
\midrule
\textbf{Long-Horizon} (8) & \textbf{40.83} & \textbf{51.41} & \textbf{48.72} \\
\quad Classify Objects & 88.00 & 97.00 & 91.00 \\
\quad Fill Egg Holder & 10.30 & 12.00 & 25.25 \\
\quad Fill Pen Holder & 7.50 & 19.80 & 35.25 \\
\quad Make a Kong in Mahjong & 0.00 & 10.00 & 0.00 \\
\quad Organize the Table & 60.00 & 62.50 & 57.50 \\
\quad Play Stacking Toy & 20.00 & 29.50 & 30.50 \\
\quad Play Tic-Tac-Toe & 67.80 & 100.00 & 75.00 \\
\quad Put Bottles into Dustbin & 73.00 & 80.50 & 75.25 \\
\bottomrule
\end{tabular*}
\end{minipage}\hfill
\begin{minipage}[t]{0.488\linewidth}
\begin{tabular*}{\linewidth}[t]{@{\extracolsep{\fill}}lrr>{\columncolor{ssrow}}r@{}}
\toprule
& \multicolumn{2}{c}{RoboICL} & \\
\cmidrule(lr){2-3}
Task & Zero & One & \method{} \\
\midrule
\textbf{Generalization} (12) & \textbf{35.48} & \textbf{51.63} & \textbf{53.13} \\
\quad Arrange Largest Number & 66.00 & 89.25 & 93.25 \\
\quad Fold Clothes & 40.00 & 95.00 & 64.00 \\
\quad Hang Mugs & 11.75 & 17.25 & 16.00 \\
\quad Make Toast & 1.25 & 35.00 & 15.00 \\
\quad Pack Objects into a Box & 13.75 & 18.75 & 49.50 \\
\quad Pour Liquid into Cup & 0.00 & 20.00 & 55.00 \\
\quad Push T & 75.00 & 60.00 & 100.00 \\
\quad Sort Nesting Dolls by Size & 15.00 & 45.00 & 15.00 \\
\quad Stack Blocks & 87.25 & 100.00 & 91.50 \\
\quad Stack Bowls & 73.75 & 87.25 & 70.25 \\
\quad Store Laptop and Headphones & 7.00 & 17.00 & 8.00 \\
\quad Sweep Blocks & 35.00 & 35.00 & 60.00 \\
\midrule
\textbf{Open} (8) & \textbf{61.63} & -- & \textbf{65.78} \\
\quad Align Blocks & 95.00 & -- & 100.00 \\
\quad Classify Objects by Language & 78.50 & -- & 97.00 \\
\quad General Pickup & 95.00 & -- & 95.00 \\
\quad Pick from Conveyor by Image & 50.00 & -- & 50.00 \\
\quad Pour by Language & 1.00 & -- & 3.00 \\
\quad Solve Equation & 85.00 & -- & 85.00 \\
\quad Stack Blocks by Language & 81.00 & -- & 95.00 \\
\quad Store Tools in Toolbox & 7.50 & -- & 1.25 \\
\midrule
\textbf{All tasks (42)} & \textbf{40.91} & -- & \textbf{53.82} \\
\textbf{Expert-demo tasks (34)} & \textbf{36.04} & \textbf{56.44} & \textbf{51.00} \\
\bottomrule
\end{tabular*}
\end{minipage}
\end{table}

\paragraph{All 42 tasks with GPT-6.2 Astra.}
We start with the full benchmark (\cref{tab:astra62,fig:teaser}).
Over the 42 tasks, \method{} raises the mean progress score of zero-shot RoboICL from 40.91 to 53.82.
It is above zero-shot RoboICL on 31 tasks, level on 7 and below on 4, and the mean of every category rises.
The gain is largest on Memory (+27.38) and Generalization (+17.65).
It is smallest on Open (+4.16), where zero-shot control already scores 85 or more on three of the eight tasks and both methods stay below 10 on \emph{Pour by Language} and \emph{Store Tools in Toolbox}.
Single tasks move further than the means, for example \emph{Swap T} from 15.00 to 85.00, \emph{Pour Liquid into Cup} from 0.00 to 55.00 and \emph{Insert Tubes} from 14.00 to 52.00.
The four tasks below zero-shot are \emph{Stack Bowls}, \emph{Organize the Table}, \emph{Store Tools in Toolbox} and \emph{Play Xylophone}, and only the last one loses more than seven points (35.00 to 5.00).

\paragraph{Against an expert's demonstration with GPT-6.2 Astra.}
On the 34 tasks that have an expert demonstration, \method{} scores 51.00 without expert data, against 36.04 for zero-shot and 56.44 for one-shot RoboICL, so it closes about three quarters of the gap between the two.
It is above one-shot RoboICL on 11 of the 34 tasks, level on 3 and below on 20.
By category, it is ahead on Generalization (53.13 vs.\ 51.63) and Memory (71.79 vs.\ 70.83) and close on Long-Horizon (48.72 vs.\ 51.41).
The remaining gap is on Precision (34.50 vs.\ 57.88), where the policy seldom completes a task alone, and \emph{Build Tower} shows the largest difference (10.50 vs.\ 73.00).
Finally, a stream can also start from the expert's demonstration instead of an empty context.
On the seven tasks on which this run is complete, it scores 71.29, against 71.96 for one-shot RoboICL (\app{app:expertstart}), so the stream does not yet add to an expert's demonstration.

\begin{table}[t]
\centering
\small
\renewcommand{\arraystretch}{1.09}
\setlength{\tabcolsep}{3pt}
\caption{\textbf{Open tasks} with GPT-6 Astra (xhigh), for which no demonstration exists. Mean progress score (0--100) on the layouts of RoboICL's evaluation. RoboProbe~\cite{zhang2026astra} and RoboICL~\cite{liu2026roboicl} are zero-shot, with published numbers.}
\label{tab:open}
\begin{tabular*}{0.95\linewidth}{@{\extracolsep{\fill}}lccc>{\columncolor{ssrow}}c>{\columncolor{ssrow}}c@{}}
\toprule
 & & \multicolumn{2}{c}{Zero-shot} & \multicolumn{2}{c}{Self-shot} \\
\cmidrule(lr){3-4}\cmidrule(l){5-6}
Task & Layouts & RoboProbe & RoboICL & \method{} & $\Delta$ \\
\midrule
Align Blocks & 50 & 50.00 & 90.00 & 94.00 & +4.00 \\
Classify Objects by Language & 50 & 46.00 & 70.80 & 79.00 & +8.20 \\
General Pickup & 50 & 84.00 & 90.00 & 94.00 & +4.00 \\
Pick from Conveyor by Image & 50 & 4.00 & 22.00 & 66.00 & +44.00 \\
Solve Equation & 50 & 40.00 & 86.00 & 92.00 & +6.00 \\
Stack Blocks by Language & 50 & 48.00 & 79.20 & 87.20 & +8.00 \\
\midrule
Mean of the six tasks & & 45.33 & 73.00 & 85.37 & +12.37 \\
\bottomrule
\end{tabular*}
\floattight
\end{table}

\paragraph{Open tasks.}
The remaining comparisons use GPT-6 Astra (xhigh) and RoboICL's published numbers.
We start with the Open tasks, which motivate this work (\cref{tab:open}).
\method{} reads the same information as zero-shot RoboICL and raises the mean score from 73.00 to 85.37, and it improves all six tasks.
The gain is largest where zero-shot is weakest, on \emph{Pick from Conveyor by Image}, where the score rises from 22.00 to 66.00.
This task asks the policy to grasp a moving object, which it rarely manages without an example, and one episode in which it did is enough for the builder.
In contrast, where zero-shot already scores 86 or more, \method{} still adds 4 to 6 points.

\begin{table}[t]
\centering
\small
\renewcommand{\arraystretch}{1.09}
\setlength{\tabcolsep}{3pt}
\caption{\textbf{Zero-shot against one-shot} with GPT-6 Astra (xhigh), on the nine tasks where RoboICL reports both. Mean progress score (0--100) on five layouts per task. G0.5~\cite{liu2026g05} is a trained VLA and OpenWAM-$\alpha$~\cite{wang2026openwam} a trained WAM. Direct is the controller of GPT-as-Policy~\cite{su2026gptaspolicy}. All columns except ours are from~\cite{liu2026roboicl}, with the means taken over these nine tasks. \method{} is scored on its stream of ten layouts (\cref{sec:protocol}). $^\dagger$ zero-shot result.}
\label{tab:ten}
\begin{tabular*}{0.98\linewidth}{@{\extracolsep{\fill}}lccccc>{\columncolor{ssrow}}c@{}}
\toprule
 & VLA & WAM & \multicolumn{2}{c}{Zero-shot} & One-shot & Self-shot \\
\cmidrule(lr){2-2}\cmidrule(lr){3-3}\cmidrule(lr){4-5}\cmidrule(lr){6-6}\cmidrule(l){7-7}
Task & G0.5 & OpenWAM & Direct & RoboICL & RoboICL & \method{} \\
\midrule
Organize the Table & 46.33 & 62.50 & 30.00 & 45.00 & 50.00 & 55.00 \\
Classify Objects by Language & 1.07 & 1.33 & 60.00 & 44.00 & 44.00$^\dagger$ & 66.00 \\
Imitate Sorting Sequence & 1.67 & 2.90 & 0.00 & 90.00 & 90.00 & 95.00 \\
Arrange Largest Number & 4.11 & 4.36 & 57.00 & 71.00 & 58.00 & 80.00 \\
Pack Objects into a Box & 17.12 & 20.83 & 50.00 & 16.00 & 36.00 & 40.00 \\
Classify Objects & 10.33 & 5.53 & 100.00 & 100.00 & 71.00 & 100.00 \\
Build Tower & 82.93 & 52.53 & 12.00 & 16.00 & 100.00 & 52.00 \\
Fold Clothes & 32.75 & 51.31 & 40.00 & 4.00 & 84.00 & 22.00 \\
Put Bottles into Dustbin & 96.30 & 94.03 & 36.00 & 70.00 & 73.00 & 80.00 \\
\midrule
Mean & 32.51 & 32.81 & 42.78 & 50.67 & 67.33 & 65.56 \\
\bottomrule
\end{tabular*}
\floattight
\end{table}

\paragraph{Zero-shot against one-shot.}
Next, \cref{tab:ten} adds \method{} to the tasks on which RoboICL compares its two settings.
\method{} is above zero-shot RoboICL on eight of the nine tasks and level on one, which zero-shot already solves, and it lifts the mean score from 50.67 to 65.56.
Our own run of zero-shot RoboICL on all ten layouts scores 49.9 (\cref{tab:ablation}), so the five further layouts are not easier.
Without any expert data, it is also above one-shot RoboICL on six of the eight tasks that have a demonstration.
Its mean stays 1.8 points below the one-shot mean of 67.33, because it is far behind on the other two.

\paragraph{When a demonstration hurts.}
The table also shows that an expert's demonstration is not always a help.
On \emph{Arrange Largest Number} and \emph{Classify Objects}, one-shot RoboICL is 13 and 29 points \emph{below} zero-shot RoboICL.
A likely reason is that the demonstration shows one layout solved in one order, and the policy follows it on layouts where its own way works better.
\method{} does not pay this price.
It scores 80.00 and 100.00 on these two tasks, because a self-shot comes from the policy's own episodes.
It shows only what the policy can do, in the way the policy does it, and Revise replaces or retires it as the stream goes on.
Conversely, where the demonstration helps, \method{} is behind only on \emph{Build Tower} and \emph{Fold Clothes}.
The policy rarely completes these tasks alone, so its self-shot shows only the first steps, whereas the expert shows all of them.

\begin{table}[t]
\centering
\small
\renewcommand{\arraystretch}{1.09}
\setlength{\tabcolsep}{3.2pt}
\caption{\textbf{Tasks with a demonstration} with GPT-6 Astra (xhigh). \method{} against one-shot RoboICL. Mean progress score (0--100) per category, with the number of tasks in parentheses, on the layouts of RoboICL's evaluation. ``W\,/\,T\,/\,L'' counts the tasks on which \method{} is above, level with and below one-shot RoboICL.}
\label{tab:cat}
\begin{tabular*}{0.86\linewidth}{@{\extracolsep{\fill}}lcc>{\columncolor{ssrow}}c>{\columncolor{ssrow}}c>{\columncolor{ssrow}}c@{}}
\toprule
 & Zero-shot & One-shot & \multicolumn{3}{c}{Self-shot} \\
\cmidrule(lr){2-2}\cmidrule(lr){3-3}\cmidrule(l){4-6}
Category & RoboProbe & RoboICL & \method{} & $\Delta$ & W\,/\,T\,/\,L \\
\midrule
Memory (5) & 51.64 & 84.00 & 83.50 & $-$0.50 & 2\,/\,1\,/\,2 \\
Precision (6) & 16.20 & 51.37 & 48.34 & $-$3.03 & 3\,/\,0\,/\,3 \\
Long-Horizon (6) & 27.50 & 58.81 & 60.03 & +1.22 & 3\,/\,0\,/\,3 \\
\midrule
All three (17) & 30.61 & 63.59 & 62.81 & $-$0.79 & 8\,/\,1\,/\,8 \\
\bottomrule
\end{tabular*}
\floattight
\end{table}

\paragraph{Tasks with a demonstration.}
On the other three categories, RoboICL reads an expert's demonstration, and \cref{tab:cat} compares \method{} with it.
Over the 17 tasks the two means are close, 62.81 against 63.59, and the 95\% interval for the difference runs from $-$5.4 to 3.6 points.
On average, the policy's own demonstration thus comes close to an expert's, while the difference on single tasks ranges from $-$20.2 to $+$11.5 points.
Task by task, it is above one-shot RoboICL on eight, level on one and below on eight.
Six of these eight, such as \emph{Build Tower} and \emph{Fasten Screws}, need many precise steps in a row, which the policy seldom completes alone.
On the other two, the expert solves nearly every layout, and \method{} loses only its first episodes (\app{app:pertask}).

\begin{figure}[t]
\centering
\includegraphics[width=\linewidth]{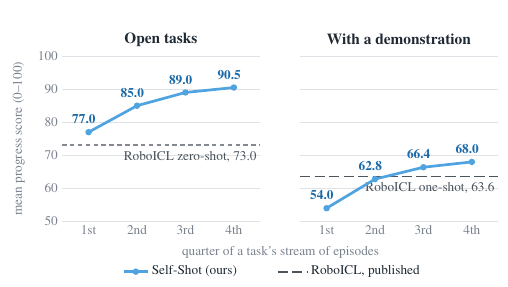}
\caption{\textbf{Learning while working.} Mean progress score of \method{} over the first, second, third and last quarter of the episodes of a task's stream. Dashed lines are the published scores of RoboICL over all layouts of the same tasks.}
\label{fig:stream}
\floattight
\end{figure}

\begin{figure*}[t]
\centering
\includegraphics[width=\textwidth]{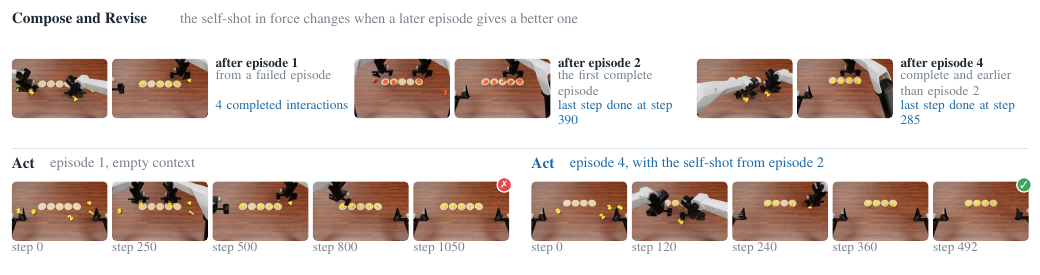}
\caption{\textbf{Qualitative results} on \emph{Arrange Largest Number}. \emph{Top:} Compose builds the first self-shot from a failed episode, and Revise replaces it when a later complete episode finishes earlier. \emph{Bottom:} the first episode, with an empty context, against a later one that reads the self-shot. Frames come from the first four episodes of a pilot run.}
\label{fig:qual}
\floattight
\end{figure*}

\paragraph{Along the stream.}
\Cref{fig:stream} then follows the score through the stream.
The first quarter includes the episodes that run with an empty context, and most of the gain arrives in the second quarter.
On the tasks with a demonstration, the curve starts below the one-shot score, and the policy needs the first half of its stream to reach the level of an expert's demonstration.
\Cref{fig:qual} illustrates such a stream on one task.

\paragraph{RoboTwin~2.0 and other systems.}
On RoboTwin~2.0, every scene differs in texture, lighting and clutter (\app{app:full}).
There \method{} lifts the success rate of zero-shot RoboICL, which we run on the same scenes, from 41.5\% to 52.0\%, so what the policy takes from its own episodes does not depend on the appearance of one scene.
Three systems on GPT-6 Astra report success rates of 51.62, 62.00 and 70.24 on all 42 tasks of RoboDojo~\cite{si2026pyrua,tian2026physevo,hu2026etm}.
Each relies on a support that \method{} does not use, such as programs over geometric primitives or tuning against the simulator, so they are not a matched comparison (\app{app:full}).

\subsection{Ablation}
\label{sec:ablation}

We now take \method{} apart on the nine tasks of \cref{tab:ten}, with the same model, layouts and order for every arm.

\begin{table}[t]
\centering
\small
\renewcommand{\arraystretch}{1.09}
\setlength{\tabcolsep}{3.4pt}
\caption{\textbf{Ablation} on the nine tasks of \cref{tab:ten} (mean progress score over the stream). $\Delta$ is the difference to the full method.}
\label{tab:ablation}
\begin{tabular*}{0.83\linewidth}{@{\extracolsep{\fill}}llcc@{}}
\toprule
 & Arm & Score & $\Delta$ \\
\midrule
\ours & \method{} (full) & 65.6 & -- \\
\midrule
\multicolumn{4}{@{}l}{\emph{What the context carries}} \\
(a) & nothing, zero-shot RoboICL & 49.9 & $-$15.7 \\
(b) & verbal lessons instead of a demonstration & 53.8 & $-$11.8 \\
(c) & the best whole episode, not sliced & 57.9 & $-$7.7 \\
(d) & Compose with 12 uniform chunks & 61.5 & $-$4.1 \\
\midrule
\multicolumn{4}{@{}l}{\emph{Judge}} \\
(e) & no interaction verdict, every held one & 58.6 & $-$7.0 \\
(f) & no episode verdict, never an ending & 62.9 & $-$2.7 \\
\midrule
\multicolumn{4}{@{}l}{\emph{Revise}} \\
(g) & no probation & 62.4 & $-$3.2 \\
(h) & first self-shot is never replaced & 60.0 & $-$5.6 \\
\bottomrule
\end{tabular*}
\floattight
\end{table}

\paragraph{What the context carries.}
The first block of \cref{tab:ablation} replaces the self-shot by something simpler.
Verbal lessons written after each episode (b), the common form of reflection~\cite{shinn2023reflexion}, recover only a quarter of the gain over zero-shot (a), so the policy needs to see actions and not only advice.
The best whole episode under the same image budget (c) is worse, since failed attempts displace useful ones, and RoboICL's 12 uniform chunks (d) hide most action rows.

\paragraph{Judge.}
Without the interaction verdict (e), the self-shot shows every held interaction, and the score drops by 7.0 points, because an interaction that did not work teaches the wrong thing.
Without the episode verdict (f), the self-shot never shows an ending, which costs 2.7 points on tasks that end with a final step such as returning the arms.

\paragraph{Revise.}
Without probation (g), a self-shot that the model wrongly judged complete stays in force, which costs 3.2 points.
Never replacing the first self-shot (h) loses 5.6 points, since it usually comes from a failed episode.

\subsection{Analysis}
\label{sec:analysis}

We now examine the model's own judgment, and then what a self-shot is worth once the loop stops.

\paragraph{How good is the model's judgment?}
\app{app:judge} compares both verdicts with the simulator on all 880 episodes, of which 533 succeed.
The interaction verdict is precise (93.1\%), so few interactions that failed enter the self-shot.
The episode verdict is conservative, as intended.
It is precise (97.3\%) and declares only 9 of the 347 failed episodes complete, while it recognises 61.7\% of the successes.
A missed success costs little, since its completed interactions still enter the self-shot through the second case of \cref{eq:compose}.
Pilot runs from the development of the method show the same asymmetry on measured data.
Moreover, with Claude Opus 5.5 judging the same episodes, both verdicts stay within 2 points, and the nine-task score moves from 65.6 to 65.0.

\paragraph{Is the gain tied to the layouts of the stream?}
The policy never sees a layout twice, but a self-shot might still fit only the stream that produced it.
We therefore stop the loop after the stream on the nine tasks and run its self-shot, without any review, on ten layouts that the stream did not contain.
It scores 69.3, against 46.3 for zero-shot RoboICL on the same layouts (\app{app:dev}).
A self-shot is therefore a reusable demonstration, not a memory of layouts.

\paragraph{Another model and other orders.}
With a second foundation model, Claude Opus 5.5, the same stream raises the score on the nine tasks from 44.3 to 59.2, a gain close to that of GPT-6 Astra.
Finally, the order of the stream matters little, and over three orders the mean moves by at most 0.9 points (\app{app:more}).

\subsection{Real robot}
\label{sec:real}

\begin{table}[t]
\centering
\small
\renewcommand{\arraystretch}{1.09}
\setlength{\tabcolsep}{5pt}
\caption{\textbf{Real robot.} Success rate (\%) over 20 layouts per task on a Franka Panda arm, with \method{} as a stream.}
\label{tab:real}
\begin{tabular*}{0.72\linewidth}{@{\extracolsep{\fill}}lc>{\columncolor{ssrow}}c>{\columncolor{ssrow}}c@{}}
\toprule
Task & Zero-shot & \method{} & $\Delta$ \\
\midrule
Arrange 2\,$\times$\,2 & 30 & 45 & +15 \\
Stack Four Cubes & 5 & 15 & +10 \\
Sort Cubes by Language & 45 & 55 & +10 \\
\midrule
Mean & 26.7 & 38.3 & +11.7 \\
\bottomrule
\end{tabular*}
\floattight
\end{table}

Finally, we run the same loop on a real robot, where no simulator provides a reset or a success flag.
The platform is a Franka Panda arm with two cameras, and the Self-Shot Builder runs as in simulation (\app{app:real}).
We use three tasks with four cubes and 20 fixed layouts each, and the baseline is zero-shot RoboICL, since no demonstration exists for them.
An operator resets the scene and notes success for evaluation only.
\Cref{tab:real} shows that \method{} raises the mean success rate from 26.7\% to 38.3\% (16 to 23 of 60 episodes) and is ahead on all three tasks.
With 20 layouts per task, each margin is two or three episodes, so we read this study as evidence that the loop runs without a simulator, not as a measurement of its gain.
\emph{Stack Four Cubes} remains the hardest, since it needs four precise placements.

\subsection{Cost and limitations}
\label{sec:cost}

\paragraph{Cost.}
A review costs two model calls and no robot time, about 4\% of the episode's tokens.
Self-shot episodes end sooner than zero-shot ones, so \method{} uses 12\% fewer tokens than zero-shot RoboICL (\app{app:cost}).

\paragraph{Limitations.}
A useful self-shot needs at least one completed interaction, and a partial self-shot is the most frequent cause of failed episodes (\app{app:pertask}).
On 2 of the 23 tasks none appears in the first ten episodes, so the self-shot shows only unfinished attempts until then.
On tasks that the policy rarely completes alone, such as the Precision tasks, a self-shot does not replace an expert.
A first stream that starts from the expert's demonstration does not improve on it yet (\app{app:expertstart}), and we leave combining the two to future work.
Finally, on the real robot a person still resets the scene between episodes.

%% file: sec/5_conclusion.tex
\section{Conclusion}
\label{sec:conclusion}

We introduced self-shot in-context learning, in which a robot policy builds its own demonstration during deployment.
\method{} realizes it by reviewing every finished episode: it slices the recording into interactions, lets the model judge which of them worked, composes those into a self-shot, and revises it as later episodes arrive.
Even failed episodes thus supply examples for later attempts.
With no expert data, environment signal or weight update, \method{} raises the mean progress score of zero-shot RoboICL from 40.9 to 53.8 over all 42 RoboDojo tasks with GPT-6.2 Astra.
With GPT-6 Astra, it gains 12.4 points on tasks without a demonstration and, on average, comes close to an expert's demonstration on tasks that have one.
The same loop also runs on RoboTwin~2.0 and on a real robot.
Future work will combine self-shots with expert demonstrations on Precision tasks and let robots reset their own scenes.

%% file: sec/5b_llm_statement.tex
\section*{LLM Usage Statement}

Foundation models are the object of this study: the models named in \cref{sec:exp} act as the robot policy and as the judge, as \cref{sec:method} describes.
Beyond that, we used LLM-based assistants (Claude and GPT models, through their coding agents) in four ways: to help write and debug the experiment code and to launch and monitor the runs; to search for related work; to refine the figures from our data and frames; and to refine the text of this paper.
The authors chose the research question, decided on the method and the experiments, checked the code, the results and the text, and take full responsibility for the content.

%% file: main.bib
@article{liu2026roboicl,
  title={{RoboICL}: Embodied In-Context Learning with {GPT-6} {Astra}},
  author={Liu, Fangcheng and Shen, Yeqing and Cheng, Anda and Mi, Weishi and Tang, Chao and Liu, Chenyuan and Xiang, Yushun and Li, Tingguang and Li, Yong-Lu and Tang, Yehui},
  journal={arXiv preprint arXiv:2609.34261},
  year={2026}
}

@article{cheng2026gptpolicy,
  title={In-Context Robot Learning with {VLM} Agents},
  author={Cheng, Dongzhou and Yi, Taoran and Fang, Ye and Zhang, Xingwu and Feng, Fan and Li, Yixuan and Zhuang, Gengxiong and Wang, Rongze and Yang, Shuai and Song, Wei and Xue, Weizhi and Wu, Minyan and Gui, Jie and Wang, Jiaqi and Wu, Tong},
  journal={arXiv preprint arXiv:2609.19138},
  year={2026}
}

@article{guo2026robodawn,
  title={Transferring the Intelligence of {VLMs} to Robotic Control},
  author={Guo, Meng-Hao and Mo, Zhe-Han and Wang, Jia-Jun and Zhang, Yi and Wang, Kejin and Deng, Yi-Xuan and Zhang, Jia-Peng and Rao, Yongming and Hu, Shi-Min},
  journal={arXiv preprint arXiv:2609.22966},
  year={2026}
}

@article{chen2026robodojo,
  title={{RoboDojo}: A Unified Sim-and-Real Benchmark for Comprehensive Evaluation of Generalist Robot Manipulation Policies},
  author={Chen, Tianxing and Chen, Yue and Li, Zixuan and Tang, Junyuan and Su, Kailun and Lu, Haoran and Wan, Weijie and Chen, Baijun and others},
  journal={arXiv preprint arXiv:2607.04434},
  year={2026}
}

@inproceedings{yin2024roboprompt,
  title={In-Context Learning Enables Robot Action Prediction in {LLMs}},
  author={Yin, Yida and Wang, Zekai and Sharma, Yuvan and Niu, Dantong and Darrell, Trevor and Herzig, Roei},
  booktitle={IEEE International Conference on Robotics and Automation},
  year={2025}
}

@article{bao2026rvicl,
  title={Recursive Video In-Context Learning for Agentic Robot},
  author={Bao, Wenrui and Liu, Xinxin and Xu, Bingxin and Shang, Yuzhang},
  journal={arXiv preprint arXiv:2610.06843},
  year={2026}
}

@inproceedings{sarch2024ical,
  title={{VLM} Agents Generate Their Own Memories: Distilling Experience into Embodied Programs of Thought},
  author={Sarch, Gabriel and Jang, Lawrence and Tarr, Michael J. and Cohen, William W. and Marino, Kenneth and Fragkiadaki, Katerina},
  booktitle={Advances in Neural Information Processing Systems},
  year={2024}
}

@inproceedings{shinn2023reflexion,
  title={Reflexion: Language Agents with Verbal Reinforcement Learning},
  author={Shinn, Noah and Cassano, Federico and Gopinath, Ashwin and Narasimhan, Karthik and Yao, Shunyu},
  booktitle={Advances in Neural Information Processing Systems},
  year={2023}
}

@inproceedings{zhao2024expel,
  title={{ExpeL}: {LLM} Agents Are Experiential Learners},
  author={Zhao, Andrew and Huang, Daniel and Xu, Quentin and Lin, Matthieu and Liu, Yong-Jin and Huang, Gao},
  booktitle={AAAI Conference on Artificial Intelligence},
  year={2024}
}

@inproceedings{ahn2022saycan,
  title={Do As {I} Can, Not As {I} Say: Grounding Language in Robotic Affordances},
  author={Ahn, Michael and Brohan, Anthony and Brown, Noah and Chebotar, Yevgen and Cortes, Omar and David, Byron and Finn, Chelsea and Fu, Chuyuan and Gopalakrishnan, Keerthana and Hausman, Karol and others},
  booktitle={Conference on Robot Learning},
  year={2022}
}

@inproceedings{liang2023cap,
  title={Code as Policies: Language Model Programs for Embodied Control},
  author={Liang, Jacky and Huang, Wenlong and Xia, Fei and Xu, Peng and Hausman, Karol and Ichter, Brian and Florence, Pete and Zeng, Andy},
  booktitle={IEEE International Conference on Robotics and Automation},
  year={2023}
}

@inproceedings{huang2023voxposer,
  title={{VoxPoser}: Composable {3D} Value Maps for Robotic Manipulation with Language Models},
  author={Huang, Wenlong and Wang, Chen and Zhang, Ruohan and Li, Yunzhu and Wu, Jiajun and Fei-Fei, Li},
  booktitle={Conference on Robot Learning},
  year={2023}
}

@inproceedings{mirchandani2023pattern,
  title={Large Language Models as General Pattern Machines},
  author={Mirchandani, Suvir and Xia, Fei and Florence, Pete and Ichter, Brian and Driess, Danny and Arenas, Montserrat Gonzalez and Rao, Kanishka and Sadigh, Dorsa and Zeng, Andy},
  booktitle={Conference on Robot Learning},
  year={2023}
}

@inproceedings{dipalo2024kat,
  title={Keypoint Action Tokens Enable In-Context Imitation Learning in Robotics},
  author={Di Palo, Norman and Johns, Edward},
  booktitle={Robotics: Science and Systems},
  year={2024}
}

@inproceedings{fu2024icrt,
  title={In-Context Imitation Learning via Next-Token Prediction},
  author={Fu, Letian and Huang, Huang and Datta, Gaurav and Chen, Lawrence Yunliang and Panitch, William Chung-Ho and Liu, Fangchen and Li, Hui and Goldberg, Ken},
  booktitle={IEEE International Conference on Robotics and Automation},
  year={2025}
}

@inproceedings{vosylius2025instant,
  title={Instant Policy: In-Context Imitation Learning via Graph Diffusion},
  author={Vosylius, Vitalis and Johns, Edward},
  booktitle={International Conference on Learning Representations},
  year={2025}
}

@inproceedings{du2023success,
  title={Vision-Language Models as Success Detectors},
  author={Du, Yuqing and Konyushkova, Ksenia and Denil, Misha and Raju, Akhil and Landon, Jessica and Hill, Felix and de Freitas, Nando and Cabi, Serkan},
  booktitle={Conference on Lifelong Learning Agents},
  year={2023}
}

@inproceedings{ma2025gvl,
  title={Vision Language Models are In-Context Value Learners},
  author={Ma, Yecheng Jason and Hejna, Joey and Wahid, Ayzaan and Fu, Chuyuan and Shah, Dhruv and Liang, Jacky and Xu, Zhuo and Kirmani, Sean and Xu, Peng and Driess, Danny and others},
  booktitle={International Conference on Learning Representations},
  year={2025}
}

@inproceedings{liu2023reflect,
  title={{REFLECT}: Summarizing Robot Experiences for Failure Explanation and Correction},
  author={Liu, Zeyi and Bahety, Arpit and Song, Shuran},
  booktitle={Conference on Robot Learning},
  year={2023}
}

@article{fang2026wicl,
  title={World In-Context Learning for Agentic Robot Manipulation},
  author={Fang, Heng and Guo, Zehui and Zhang, Yuehan and Du, Mingyang and Liang, Dingkang and Bai, Xiang},
  journal={arXiv preprint arXiv:2611.12885},
  year={2026}
}

@article{wang2026shaper,
  title={Self-Evolving Embodied Agents via Skill-Harness Evolution},
  author={Wang, Peidong and Ma, Zhiming and Chang, Ying and Luo, Xufang and Zhang, Yiqun and Wang, Zihan and Yang, Xiaocui and Feng, Shi and Yang, Yuqing and Li, Dongsheng},
  journal={arXiv preprint arXiv:2608.11350},
  year={2026}
}

@article{du2026sera,
  title={From {VLM} Planners to Robotic Agents: Self-Evolving Harnesses for History-Dependent Manipulation},
  author={Du, Tingwen and Guo, Haoyu and Zhang, Hanxue and Wang, Xuanxu and Dong, Junting and Gao, Chao and Han, Mingfei and Lu, Tao and Yu, Mulin and Shen, Chunhua and Chang, Xiaojun and Li, Zhihui},
  journal={arXiv preprint arXiv:2610.29560},
  year={2026}
}

@article{kumar2026aor,
  title={Act-Observe-Rewrite: Multimodal Coding Agents as In-Context Policy Learners for Robot Manipulation},
  author={Kumar, Vaishak},
  journal={arXiv preprint arXiv:2603.04466},
  year={2026}
}

@article{huang2026rax,
  title={Scaling Online Exploration for Robot Agents},
  author={Huang, Runhan and Zhang, Xiangcheng and Chen, Haoyu and Li, Yitong and Wang, Yen-Jen and Lyu, Bohan and Ye, Haotian and Hong, Chuye and others},
  journal={arXiv preprint arXiv:2610.22496},
  year={2026}
}

@article{hu2026etm,
  title={Embodied {Turing} Machines: Stateful Code for Robot Recursive Self-Improvement},
  author={Hu, Kairui and Hu, Siyuan and Hong, Fangzhou and Chen, Zhaoxi and Liu, Ziwei},
  journal={arXiv preprint arXiv:2610.12369},
  year={2026}
}

@inproceedings{yang2022selfshot,
  title={Less than Few: Self-Shot Video Instance Segmentation},
  author={Yang, Pengwan and Asano, Yuki M. and Mettes, Pascal and Snoek, Cees G. M.},
  booktitle={European Conference on Computer Vision},
  year={2022}
}

@article{zhang2026astra,
  title={An Unexpected Robot Policy: Early Evaluations of {GPT-6} {Astra} on {RoboDojo} and Beyond},
  author={Zhang, Wenbo and Wang, Kaixuan and Ouyang, Yutao and Huang, Xiaoyu and Li, Liyang and Su, Kailun and Jin, Weiyang and Chai, Wenhao and others},
  journal={arXiv preprint arXiv:2609.24170},
  year={2026}
}

@inproceedings{chen2025robotwin2,
  title={{RoboTwin} 2.0: A Scalable Data Generator and Benchmark with Strong Domain Randomization for Robust Bimanual Robotic Manipulation},
  author={Chen, Tianxing and Chen, Zanxin and Chen, Baijun and Cai, Zijian and Liu, Yibin and Li, Zixuan and Liang, Qiwei and Lin, Xianliang and others},
  booktitle={International Conference on Machine Learning},
  year={2026}
}

@article{ding2026zetta,
  title={{Zetta} $\zeta$: An Efficient Closed-Loop Embodied Harness for Self-Evolving Physical Intelligence},
  author={Ding, Xin and Mi, Liang and Huang, Mingzhe and Wang, Zixuan and Zhang, Chao and Hao, Zixu and Chen, Fu and Li, Xiangyu and others},
  journal={arXiv preprint arXiv:2608.16590},
  year={2026}
}

@article{ju2026embodiskill,
  title={{EmbodiSkill}: Skill-Aware Reflection for Self-Evolving Embodied Agents},
  author={Ju, Ruofei and Wang, Xinrui and Ding, Xin and Yang, Yifan and Wu, Hao and Jiang, Shiqi and Zhang, Qianxi and Wen, Hao and others},
  journal={arXiv preprint arXiv:2605.10332},
  year={2026}
}

@article{bai2026skillrsi,
  title={Compile Once, Run Cheap: Frozen, Portable Skills for Embodied Agents, and What Recursive Self-Improvement Adds},
  author={Bai, Jingwen and Bai, Guochao and Zhang, Canbo and Li, Shuangqi and Hu, Minchao and Huang, Weichun and Liu, Shuang},
  journal={arXiv preprint arXiv:2610.25114},
  year={2026}
}

@article{zhang2026harnessvla,
  title={{Harness} {VLA}: Steering Frozen {VLAs} into Reliable Manipulation Primitives via Memory-Guided Agents},
  author={Zhang, Yixian and Zhang, Huanming and Gao, Feng and Li, Xiao and Liu, Zhihao and Nie, Yi and Zhu, Chunyang and Qiu, Jiaxing and others},
  journal={arXiv preprint arXiv:2607.08448},
  year={2026}
}

@article{chen2026showharness,
  title={{Show-Harness}: Just a {VLM} Agent Can Play Robots},
  author={Chen, Yanzhe and Bai, Zechen and Cao, Zhijun and Zeng, Wenzheng and Lin, Kevin Qinghong and Lin, Yiqi and Liang, Guoqiang and Ma, Kevin Yuchen and Huang, Qiming and Shou, Mike Zheng},
  journal={arXiv preprint arXiv:2609.10522},
  year={2026}
}

@article{pala2026membodied,
  title={{MemBodied}: Recurrent Associative Memory for Vision-Language-Action Models},
  author={Pala, Tej Deep and Majumder, Navonil and Goh, Bryce and Yee, Raphael and Yang, Jianfei and Chen, Liming and Poria, Soujanya},
  journal={arXiv preprint arXiv:2609.28256},
  year={2026}
}

@article{yang2026icivla,
  title={{ICI-VLA}: In-Context Imitation with Spatiotemporally Aligned Demonstrations for Vision-Language-Action Models},
  author={Yang, Songhua and Liu, Ziyu and Li, Xuetao and Xiao, Ruqi and Zhu, Kangxin and Li, Miao},
  journal={arXiv preprint arXiv:2609.07581},
  year={2026}
}

@article{naouali2026vlcp,
  title={{VLCP}: Vision Language Control Policy Closed-Loop Code Replanning for Robot Manipulation},
  author={Naouali, Dhia and Wu, Minghan and Wong, Claudia and Puthran, Abhinav and Younis, Omar G.},
  journal={arXiv preprint arXiv:2608.16978},
  year={2026}
}

@article{giridhar2026qplanning,
  title={Beyond Imitation: Self-Improving Robot Policies via Off-Policy {Q}-Planning},
  author={Giridhar, Varun and Khandelwal, Anant and Collins, Jeremy A. and Georgiev, Ignat and Garg, Animesh},
  journal={arXiv preprint arXiv:2608.21204},
  year={2026}
}

@article{liu2026g05,
  title={G0.5: One Autoregressive Stream for Robot Reasoning and Action},
  author={Yicheng Liu and Zibin Dong and Baijun Ye and Tianyuan Yuan and Tao Jiang and Anqi Yang and Shicheng Cao and Haonan Liu and others},
  journal={arXiv preprint arXiv:2608.11739},
  year={2026}
}

@article{wang2026openwam,
  title={{OpenWAM}: An Open, Modular Exploration Towards Systematic World-Action Model Pretraining},
  author={Yuran Wang and Siqiao Huang and Mingleyang Li and Chenhao Zhang and Jiaqi Liang and Weiyang Jin and Yue Chen and Xuemin Chi and others},
  journal={arXiv preprint arXiv:2609.07398},
  year={2026}
}

@article{si2026pyrua,
  title={Fewer Tokens, Better Action: {GPT-6} {Astra} Robot Agents with 14\% Higher Success Rate but 65\% Fewer Tokens},
  author={Ruiyang Si and Jianxin Bi and Shunyu Yang and Rui Ni and Wenbo Huang and Qiang Wang and Shulong Jiang and Yintianrun Zhang and others},
  journal={arXiv preprint arXiv:2610.01939},
  year={2026}
}

@article{tian2026physevo,
  title={{PhysEvo}: {Astra} Can Act, Let It},
  author={Wenqing Tian and Zeyu Zhang and Zhaocheng Liu and Fengwei Liu and Qiang Liu and Liang Wang},
  journal={arXiv preprint arXiv:2610.08995},
  year={2026}
}

@inproceedings{sarukkai2025selfgen,
  title={Self-Generated In-Context Examples Improve {LLM} Agents for Sequential Decision-Making Tasks},
  author={Vishnu Sarukkai and Zhiqiang Xie and Kayvon Fatahalian},
  booktitle={Advances in Neural Information Processing Systems},
  year={2025}
}

@article{zhao2026retrievesteer,
  title={{Retrieve-then-Steer}: Online Success Memory for Test-Time Adaptation of Generative {VLAs}},
  author={Jianchao Zhao and Huoren Yang and Yusong Hu and Yuyang Gao and Qiguan Ou and Cong Wan and SongLin Dong and Zhiheng Ma and Yihong Gong},
  journal={arXiv preprint arXiv:2605.10094},
  year={2026}
}

@article{zhang2026traceflow,
  title={{TraceFlow}: Guiding Frozen Flow-Matching Robot Policies with Success and Failure Traces},
  author={Jiaxuan Zhang and Ruizhe Liu and Yu Zhang and Yanchao Yang},
  journal={arXiv preprint arXiv:2609.20646},
  year={2026}
}

@article{liu2026robotaembed,
  title={Robota-Embed: Unified {VLA} Embeddings for Robot In-Context Learning and Evolution},
  author={Yunze Liu and Jing Wang and Shenrui Wu and Wenkun He and Guanqi Zhan and Xianzheng Ma and Junyu Chen and Wenhang Ge and others},
  journal={arXiv preprint arXiv:2610.19495},
  year={2026}
}

@article{chen2026zeva,
  title={Zeva: In-Context Causal Learning for Generalizable Embodied Manipulation},
  author={Fu Chen and Xin Ding and Bingjia Huang and Xiangyu Li and Mingju Wang and Jiawei He and Kun Li and Wei Sun and others},
  journal={arXiv preprint arXiv:2608.30880},
  year={2026}
}

@article{he2026astraexp,
  title={Robot Manipulation with {GPT-6-Astra}: Body Knowledge, Experience Reuse, Emergent Skills, and {Sim2Real} Transfer},
  author={Sida He and Lingxi Xie and Yunning Cao and Pengfei Chen and Kaiwen Duan and Jiannan Ge and Xinyue Huo and Jiacheng Shao and Qi Tian},
  journal={arXiv preprint arXiv:2609.31770},
  year={2026}
}

@article{kim2026bridging,
  title={Bridging Frontier Reasoning and Robot Execution: From Autonomous Demonstration Generation to Dense Language Supervision},
  author={Bosung Kim and Alexander Trevithick and Ruiyi Wang and Prithviraj Ammanabrolu},
  journal={arXiv preprint arXiv:2610.03615},
  year={2026}
}

@article{bao2026roboharnevo,
  title={{RoboHarn-Evo}: Evolving Hierarchical Physical Knowledge for Self-Improving Robotic Manipulation},
  author={Shifeng Bao and Fanding Huang and Yihan Lin and Youhe Feng and Guanlin Li and Chen Zhao and Yang Li and Jiawei He and Cheng Chi and Jing Zhang},
  journal={arXiv preprint arXiv:2609.37583},
  year={2026}
}

@article{yu2026robodoctor,
  title={{RoboDoctor}: Training-Free Recursive Self-Improvement for Robot Policies},
  author={Heyang Yu and Haomin Li and Sihang Li and Jixin Yan and Shiyun Peng and Wanqi Zhong and Tianyu Xin and Yuan Yao and Xiaoyu Tian and Yiming Li},
  journal={arXiv preprint arXiv:2610.35604},
  year={2026}
}

@article{zeng2026lexp,
  title={Learning from Physical Experience: Context-Space Adaptation for Robotic Manipulation},
  author={Yihan Zeng and Yisu Li and Kaixin Huang and Marc WuDunn and Amelia Kovacs and Mikael Harseno and Kimmy Lin and Porter Hunley and others},
  journal={arXiv preprint arXiv:2610.41320},
  year={2026}
}

@article{macesanu2026victr,
  title={{VICTR}: Value-Informed In-Context Learning for Vision-Language-Action Models},
  author={Luca Macesanu and Tianluo Zhang and Aditya Patil and Archit Sharma and Kevin Angers and Christopher M. Clark and Chen Feng and Juexiao Zhang},
  journal={arXiv preprint arXiv:2611.08698},
  year={2026}
}

@article{jiang2026robottt,
  title={{RoboTTT}: Context Scaling for Robot Policies},
  author={Yunfan Jiang and Yevgen Chebotar and Ruijie Zheng and Fengyuan Hu and Yunhao Ge and Jimmy Wu and Tianyuan Dai and Scott Reed and others},
  journal={arXiv preprint arXiv:2607.15275},
  year={2026}
}

@article{huang2026iclsurvey,
  title={In-Context Learning for Robots: Methods and Applications},
  author={Haojian Huang and Zexi Li and Junhao Guo and Yehang Zhang and Wenxuan Peng and Bohan Zhou and Weilin Ruan and Leyi Wu and others},
  journal={arXiv preprint arXiv:2609.36012},
  year={2026}
}

@article{wang2026tactileeta,
  title={Embodied Task Agents Can Perform Fine Manipulation through Tactile In-Context Learning},
  author={Yubang Wang and Zezheng Huai and Yifei Zhang and Jinhao Wu and Yitong Chen and Haozhe Zhang and Sixian Li and Jingjing Gong and others},
  journal={arXiv preprint arXiv:2610.27613},
  year={2026}
}

@article{yang2026astratactile,
  title={{GPT-6} {Astra} Is a Native Visuo-Tactile Policy for Contact-Rich Manipulation},
  author={Chen Yang and Linzhe Shi and Hang Zhang and Mu Xu and Jiansheng Fan and Chen Wang},
  journal={arXiv preprint arXiv:2610.26846},
  year={2026}
}

@article{zhang2026selfadaptive,
  title={Self-Adaptive {VLA} for Robust Robot Deployment},
  author={Hongxin Zhang and Chunru Lin and Tsun-Hsuan Wang and Zhenjia Xu and Chuang Gan},
  journal={arXiv preprint arXiv:2609.30092},
  year={2026}
}

@article{li2026simpleicl,
  title={In-context Robot Learning Made Simple: A Democratized Recipe for Manipulation Tasks},
  author={Minxing Li and Minghao Han and Weizhi Zhao and Hanwen Wang and Xiangshuo Liu and Shuyao Shang and Jingxiang Zhou and Mingchao Sun and others},
  journal={arXiv preprint arXiv:2609.38173},
  year={2026}
}

@inproceedings{palma2026bicicle,
  title={Bimanual Robot Manipulation via Multi-Agent In-Context Learning},
  author={Alessio Palma and Indro Spinelli and Vignesh Prasad and Luca Scofano and Yufeng Jin and Georgia Chalvatzaki and Fabio Galasso},
  booktitle={Conference on Robot Learning},
  year={2026}
}

@inproceedings{sato2026sail,
  title={{SAIL}: Test-Time Scaling for In-Context Imitation Learning with {VLM}},
  author={Makoto Sato and Yusuke Iwasawa and Yujin Tang and So Kuroki},
  booktitle={IEEE/RSJ International Conference on Intelligent Robots and Systems},
  year={2026}
}

@inproceedings{ding2026contextflow,
  title={{ContextFlow}: In-Context Flow Matching for Robot Manipulation},
  author={Jian Ding and Xianjie Dai and Roei Herzig and Nussair Hroub and Jinjie Mai and Dengxin Dai and Bernard Ghanem and Mohamed Elhoseiny},
  booktitle={European Conference on Computer Vision},
  year={2026}
}

@inproceedings{sridhar2025ricl,
  title={{RICL}: Adding In-Context Adaptability to Pre-Trained Vision-Language-Action Models},
  author={Kaustubh Sridhar and Souradeep Dutta and Dinesh Jayaraman and Insup Lee},
  booktitle={Conference on Robot Learning},
  year={2025}
}

@misc{su2026gptaspolicy,
  title={{GPT} 6 {Astra} as an Embodied Policy},
  author={Su, Jiayi and Zheng, Yixin and Yan, Mi and Yi, Li and Zhang, Zhizheng and Wang, He},
  howpublished={Technical report and code, \url{https://github.com/anonymous-report-421/GPT-as-Policy}},
  year={2026}
}

@article{guan2026seek,
  title={{SEEK}: Self-Evolution through Execution Knowledge for Agentic Robot Manipulation},
  author={Guan, Zeyang and Zhao, Qihao and Gong, Rui and Zhang, Haitian and Dai, Yalun and Huang, Yangyu and Xiao, Lingao and Du, Haozhe and Yu, Xuehui and Lu, Ye and Gao, Jianjun and Wang, Ruoyu and Bai, Haowen and Li, Hao and Li, Scarlett and Yap, Kim-Hui},
  journal={arXiv preprint arXiv:2611.33915},
  year={2026}
}
